\documentclass{article}
\usepackage{microtype}
\usepackage{graphicx}
\graphicspath{{results/}}
\usepackage{subcaption}
\usepackage{booktabs}
\usepackage{xurl}
\usepackage{hyperref}

\usepackage[preprint]{icml2027}
\usepackage{etoolbox}

\makeatletter
\patchcmd{\printAffiliationsAndNotice}
    {{ }Correspondence to: \icmlcorrespondingauthor@text.}
    {}
    {}
    {\PackageWarning{GenStep}{Correspondence patch failed}}
\makeatother

\usepackage{amsmath,amssymb,mathtools,amsthm}
\usepackage[capitalize,noabbrev]{cleveref}

\theoremstyle{plain}

\theoremstyle{remark}

\newcommand{\papertitle}[1]{Generative Search Steps for Black-Box Optimization}
\icmltitlerunning{\papertitle{ }}

\hypersetup{
    pdfauthor={Jin-Mao Jia, Bing-Chuan Wang, Zhi Wang, Biao Luo},
    pdftitle={\papertitle{ }},
    pdfsubject={Preprint}
}

\begin{document}

\raggedbottom

\twocolumn[
\icmltitle{\texorpdfstring{\papertitle{\\}}{\papertitle{ }}}

\begin{icmlauthorlist}
    \icmlauthor{Jin-Mao Jia}{csu}
    \icmlauthor{Bing-Chuan Wang}{csu}
    \icmlauthor{Zhi Wang}{nju}
    \icmlauthor{Biao Luo}{csu}
\end{icmlauthorlist}

\icmlaffiliation{csu}{Central South University, Changsha, Hunan 410083, China}
\icmlaffiliation{nju}{Nanjing University, Nanjing, Jiangsu 210093, China}

\icmlcorrespondingauthor{}{}

\icmlkeywords{}

\vskip 0.3in
]
\printAffiliationsAndNotice{}

\begin{abstract}

Generative modeling has shown promise in black-box optimization by learning distributions over promising solutions from past evaluations. However, a fundamental task in many optimization methods is to construct effective search steps that determine in which direction and how far to move from a given point. By modeling solution distributions directly, existing generative methods often leave search steps implicit and underutilize the improvement relationships among previously evaluated solutions. To better align generative modeling with the optimization process, we propose \textbf{Gen}erative Search \textbf{Step}s \textbf{(GenStep)}, a novel framework that directly models the conditional distribution of search steps given a starting point. By extracting displacements from inferior to superior solutions in the evaluation archive, GenStep exploits historical improvement relations and learns to generate diverse search steps via conditional flow matching. To complete the optimization framework, we further propose a feedback-driven mechanism for adaptive starting-point sampling and adopt acquisition-guided candidate selection. GenStep achieves the lowest mean final objective value on all 12 synthetic and 6 real-world tasks, outperforming the best baseline by over 50\% on 13 tasks. It also reduces mean wall-clock time by 36.4\%–67.4\% against the fastest generative baseline on three representative tasks.

\end{abstract}

\section{Introduction}
\label{sec:introduction}

Black-box optimization arises in many scientific and engineering applications, including robotic control~\citep{widmer2023tuning}, materials design~\citep{honarmandi2022accelerated}, and hyperparameter optimization~\citep{snoek2012practicalbo}. In such problems, objective functions are typically unknown in analytical form and can only be accessed through function evaluations, which are often costly and therefore limited in number~\citep{jones1998ego,frazier2018bo}.

\begin{figure}[t]
    \centering
    \includegraphics[width=\columnwidth]{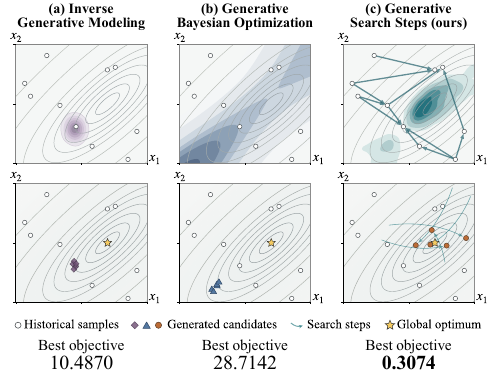}
    \caption{Illustrative comparison of three generative modeling paradigms for black-box optimization. 
    (a) Inverse generative modeling learns conditional distributions of solutions given target objective values. 
    (b) Generative Bayesian optimization learns proposal distributions guided by acquisition functions or posterior inference. 
    (c) GenStep leverages historical improvement relations to learn distributions of search steps conditioned on their starting points, incorporating adaptive starting point sampling and acquisition-guided candidate selection. 
    All three paradigms are illustrated by minimizing $f(\mathbf{x})=(x_1-2)^2+x_2^2+4(x_1-x_2-2)^2$ on $[-5,5]^2$, with 10 shared initial observations and 5 new evaluations per paradigm.
    }
    \label{fig:motivation}
\end{figure}

Recent advances in generative modeling offer new opportunities for black-box optimization by enabling the generation of diverse candidates from complex distributions learned from past evaluations~\citep{brookes2019cbas,steinberg2025vsd,yun2025dibo,oliveira2026genbo}. 

A representative paradigm is inverse generative modeling, which learns conditional distributions of solutions given objective values and generates candidates by conditioning on a desired objective value~\citep{kumar2020mins,krishnamoorthy2023ddom,wu2024diffbbo}. 
However, learning such distributions from limited evaluations is challenging because solutions with similar objective values may be scattered across distant regions of the search space. More fundamentally, accurately modeling the distributions of solutions associated with observed objective values does not necessarily translate into the ability to generate better solutions, particularly when the desired objective value lies beyond the observed range.

Another line of research combines generative modeling with Bayesian optimization, using surrogate-informed acquisition functions or posterior inference to guide the learning of proposal distributions~\citep{swersky2020amortized,jain2022biological,yun2025dibo,oliveira2026genbo}. However, this coupling makes the learned proposal distribution susceptible to surrogate model errors, potentially directing the search toward regions whose potential is overestimated, particularly when observations are sparse.

Despite their different forms of guidance, both lines of research focus primarily on learning distributions over candidate solutions, as illustrated in panels (a) and (b) of Figure~\ref{fig:motivation}. From an optimization perspective, however, constructing effective search steps is a fundamental task in many algorithms. These algorithms draw on different sources of information to determine search directions and step lengths. Gradient-based methods use local gradients, sometimes supplemented by curvature information~\citep{dennis1977quasinewton,conn2000trust,nocedal2006numerical}. Among derivative-free approaches, direct search methods~\citep{kolda2003direct,larson2019derivativefree} use objective values at trial points to guide subsequent steps, while evolution strategies~\citep{beyer2002es,hansen2016cma} use candidate rankings to adapt the distributions from which search steps are sampled.

In black-box optimization, improvement relations among previously evaluated solutions provide a natural source of supervision for learning search steps. Pairing inferior solutions with superior ones yields numerous examples of improving displacements even from limited observations. Modeling these displacements may help capture common patterns of improvement across different starting points and allows step lengths to be adjusted while preserving search directions. Moreover, multiple directions and step lengths can lead to improvement from the same point, making conditional generative modeling particularly well suited to this task. Although recent studies have explored generative modeling of optimization trajectories and updates~\citep{dao2025root, jiang2026evogo}, learning starting-point-conditioned search step distributions from historical improvement relations remains underexplored. This raises a natural question: \textit{Can generative models learn from limited historical observations to construct diverse and effective search steps from a given starting point?}

To this end, we propose \textbf{Gen}erative Search \textbf{Step}s \textbf{(GenStep)}, a generative framework that explicitly learns to construct search steps for black-box optimization. GenStep addresses three fundamental search decisions: how to construct search steps, where to initiate them, and which resulting candidates to evaluate. Specifically, GenStep uses flow matching to learn distributions of search steps conditioned on their starting points directly from historical improvement relations. This avoids the need for extrapolating target objective values or using surrogate predictions to train the generator. To complement search step generation, we further propose a feedback-driven mechanism for adaptive starting-point sampling and employ an acquisition function to select promising candidates for evaluation. Figure~\ref{fig:motivation} illustrates how GenStep differs from inverse generative modeling and generative Bayesian optimization. Our main contributions are summarized as follows.

\begin{itemize}
    \item \textbf{Generative search step construction.} We formulate search step construction as a conditional generation problem and propose a framework that learns distributions of search steps given their starting points. By exploiting improvement relations among historical solutions, GenStep learns to generate diverse search directions and step lengths without requiring additional function evaluations for training data construction or recorded optimization trajectories.

    \item \textbf{Adaptive generative search.} We develop a unified probabilistic formulation that connects starting-point sampling, search step generation, and candidate selection. Building on this formulation, we propose a feedback-driven mechanism to adapt the starting region and employ acquisition-guided candidate selection to allocate the evaluation budget.

    \item \textbf{Extensive empirical evaluation.} GenStep achieves the lowest mean final objective value on all 18 tasks, outperforming the best available baseline by over 50\% on 13 tasks. It also reduces mean wall-clock time by 36.4\%--67.4\% relative to the fastest generative baselines on three representative tasks.

\end{itemize}

\section{Related Work}
\label{sec:related}

\subsection{Generative Modeling for Candidate Generation}

Early studies on generative optimization explore different ways of modeling distributions over desirable solutions. MINs~\citep{kumar2020mins} learns inverse mappings from objective values to candidate solutions, while CbAS~\citep{brookes2019cbas} employs adaptive sampling to learn distributions conditioned on desired properties. With the development of diffusion models, DDOM~\citep{krishnamoorthy2023ddom} introduces objective-conditioned diffusion for offline black-box optimization. Subsequent studies explore various ways of guiding generative sampling, including reward-guided generation~\citep{yuan2023reward}, surrogate-based guidance~\citep{chen2024rgd}, and joint modeling of solutions and objective values~\citep{zhou2026mango}. Recent work has further explored generative sampling for optimization problems with unknown constraints~\citep{kong2025diffusion}.

Generative modeling has also been extended to sequential black-box optimization, where newly acquired evaluations inform subsequent candidate generation. VSD~\citep{steinberg2025vsd} employs variational inference to learn distributions over promising solutions in a batch-sequential setting. Diff-BBO~\citep{wu2024diffbbo} uses an acquisition function in the objective space to determine target values for conditional generation, while DiBO~\citep{yun2025dibo} combines diffusion modeling with posterior inference for high-dimensional optimization. GenBO~\citep{oliveira2026genbo} learns proposal distributions directly from utility information to guide candidate sampling. More recently, SPARROW~\citep{dufour2026sparrow} employs a fixed generative model as a structural prior and uses rank-based archival information to guide candidate refinement.

\subsection{Generative Modeling of Optimization Trajectories and Updates}

Beyond modeling distributions over desirable solutions, recent studies have explored generative modeling of optimization trajectories and updates. BONET~\citep{mashkaria2023bonet} and GTG~\citep{yun2024gtg} learn to generate improvement trajectories through autoregressive and conditional diffusion models, respectively. Diffusion evolution~\citep{zhang2025diffevo} draws on the connection between diffusion and evolutionary processes to refine solutions, while ROOT~\citep{dao2025root} learns probabilistic bridges between solutions of different qualities using solution pairs constructed from GP-based synthetic functions.

Closely related to our work, EvoGO~\citep{jiang2026evogo} learns deterministic transformations between groups of inferior and superior solutions to drive population evolution. In contrast, GenStep exploits finer-grained improvement relations by pairing each archived solution with all better solutions. Through conditional flow matching, it learns distributions of search steps conditioned on their starting points, enabling diverse search directions and step lengths. GenStep further simplifies generator training by avoiding inverse mappings and cycle reconstruction and reserving surrogate guidance for candidate selection.

\section{Preliminaries}
\label{sec:background}

\subsection{Problem Formulation}

We consider the following expensive black-box optimization problem:
\begin{equation}
    \mathbf{x}^{\star}
    \in \arg\min_{\mathbf{x}\in\mathcal{X}} f(\mathbf{x}),
    \label{eq:problem}
\end{equation}
where $f:\mathcal{X}\rightarrow\mathbb{R}$ is an unknown objective function and $\mathcal{X}$ is the normalized $d$-dimensional box-constrained search space. The objective function can only be accessed through function evaluations, with a total evaluation budget of $N$.

After $n\leq N$ evaluations, the historical archive is $\mathcal{D}_n=\{(\mathbf{x}_i,y_i)\}_{i=1}^{n}$, where $y_i=f(\mathbf{x}_i)$. The best observed objective value is $y_n^{\star}=\min_{1\leq i\leq n}y_i$.

\subsection{Conditional Flow Matching}

Conditional flow matching learns a time-dependent velocity field $\mathbf{v}_{\theta}(\mathbf{z},t,\mathbf{c})$ to transport samples from a source distribution $p_0$ to a target distribution $p_1(\mathbf{z}\mid\mathbf{c})$ conditioned on $\mathbf{c}$~\citep{lipman2023fm}.

Given independently sampled $\mathbf{z}_0\sim p_0$ and $\mathbf{z}_1\sim p_1(\cdot\mid\mathbf{c})$, a straight-line interpolation is defined as $\mathbf{z}_t=(1-t)\mathbf{z}_0+t\mathbf{z}_1$, where $t\sim\mathcal{U}(0,1)$~\citep{liu2023rectified}. The training objective is as follows:
\begin{equation}
    \mathcal{L}(\theta)
    =
    \mathbb{E}
    \left[
    \left\|
    \mathbf{v}_{\theta}(\mathbf{z}_t,t,\mathbf{c})
    -(\mathbf{z}_1-\mathbf{z}_0)
    \right\|_2^2
    \right].
    \label{eq:cfm_loss}
\end{equation}
For a given condition $\mathbf{c}$, new samples are generated by solving the ordinary differential equation:
\begin{equation}
    \frac{d\mathbf{z}_t}{dt}
    =\mathbf{v}_{\theta}(\mathbf{z}_t,t,\mathbf{c}),
    \qquad \mathbf{z}_0\sim p_0,
    \label{eq:flow_ode}
\end{equation}
from $t=0$ to $t=1$.

\subsection{Gaussian Process and Expected Improvement}

Bayesian optimization combines probabilistic surrogate models with acquisition functions to guide function evaluation~\citep{jones1998ego,snoek2012practicalbo}. Given a training set $\mathcal{D}_{\mathrm{GP}}\subseteq\mathcal{D}_n$, a Gaussian process 
 (GP)
provides the posterior predictive distribution~\citep{rasmussen2006gpml}:
\begin{equation}
    f(\mathbf{x})\mid\mathcal{D}_{\mathrm{GP}}
    \sim
    \mathcal{N}\left(
    \mu(\mathbf{x}),\sigma^2(\mathbf{x})
    \right),
    \label{eq:gp_posterior}
\end{equation}
where $\mu(\mathbf{x})$ and $\sigma(\mathbf{x})$ are the predictive mean and standard deviation, respectively.

For minimization, the expected improvement (EI)
over the best observed objective value is defined~\citep{jones1998ego}:
\begin{equation}
\begin{aligned}
    \operatorname{EI}(\mathbf{x})
    &=\mathbb{E}\left[
    \max\left(y_n^{\star}-f(\mathbf{x}),0\right)
    \mid\mathcal{D}_{\mathrm{GP}}
    \right] \\
    &=(y_n^{\star}-\mu(\mathbf{x}))\Phi(\gamma)
    +\sigma(\mathbf{x})\phi(\gamma),
\end{aligned}
\label{eq:ei}
\end{equation}
where the second equality holds for $\sigma(\mathbf{x})>0$, with $\gamma=(y_n^{\star}-\mu(\mathbf{x}))/\sigma(\mathbf{x})$, and $\Phi$ and $\phi$ denote the standard normal cumulative distribution function and probability density function, respectively.

\begin{figure*}[!t]
\centering
\includegraphics[width=\textwidth]{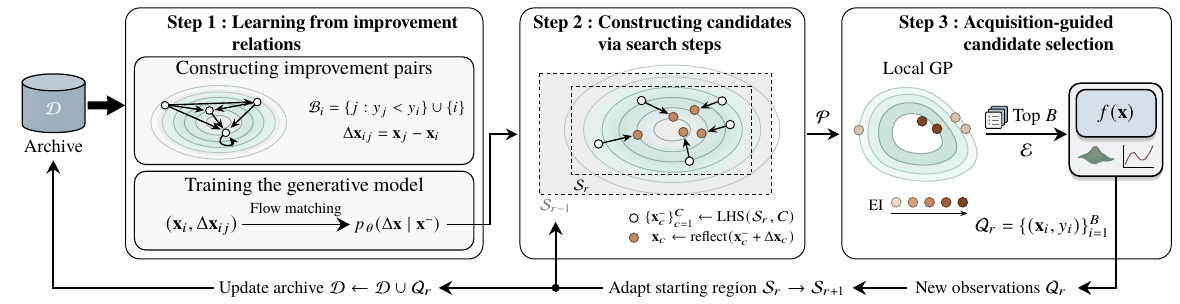}
\caption{GenStep framework. In Step 1, $\mathcal{B}_i$ contains the indices of solutions better than $\mathbf{x}_i$ and the index of $\mathbf{x}_i$ itself. In Step 2, $C$ starting points are drawn from the starting region $\mathcal{S}_r$ via Latin hypercube sampling (LHS) to generate the candidate pool $\mathcal{P}$, where $\operatorname{reflect}$ denotes coordinatewise reflection for boundary handling. In Step 3, the $B$ candidates with the highest expected improvement (EI) form the evaluation set $\mathcal{E}$ and are evaluated to obtain new observations $\mathcal{Q}_r$.}
\label{fig:odgm-framework}
\end{figure*}

\section{Generative Search Steps}
\label{sec:method}

\subsection{A Probabilistic View of Search Step Construction}
\label{sec:optimization-distributions}

Given a starting point $\mathbf{x}^{-}$, a search step $\Delta\mathbf{x}$ determines an endpoint $\mathbf{x}^{+}=\mathbf{x}^{-}+\Delta\mathbf{x}$, which is mapped into the search domain by coordinatewise reflection. Since multiple directions and step lengths may lead to improvement from the same starting point, we formulate search step construction as sampling from a conditional distribution $p(\Delta\mathbf{x}\mid\mathbf{x}^{-})$.

While this conditional distribution characterizes how to move from a given point, an optimization algorithm must also determine where to sample starting points and which resulting candidates to evaluate. Let $q(\mathbf{x}^{-})$ denote the distribution of starting points. At a given optimization round, consider a candidate chosen uniformly at random from the generated pool, and let $A$ denote the event that this candidate is selected for evaluation.

By Bayes' rule and the chain rule of probability, the joint distribution of starting points and search steps conditioned on selection is given by: 
\begin{equation}
\begin{aligned}
&p(\mathbf{x}^{-},\Delta\mathbf{x}\mid A)\\
&\propto
\underbrace{q(\mathbf{x}^{-})}_{\text{Where to start}}\,
\underbrace{p(\Delta\mathbf{x}\mid\mathbf{x}^{-})}_{\text{How to move}}\,
\underbrace{p(A\mid\mathbf{x}^{-},\Delta\mathbf{x})}_{\text{What to evaluate}},
\end{aligned}
\label{eq:joint-guided-distribution}
\end{equation}
where the derivation is provided in {Appendix}.

This factorization guides the design of GenStep. Specifically, GenStep adapts the starting point distribution based on evaluation feedback, learns conditional search step distributions from historical improvement relations, and uses an acquisition function to select promising candidates for evaluation.

\subsection{Overview of Generative Search Steps}
\label{sec:GenStep-overview}
Figure~\ref{fig:odgm-framework} illustrates how GenStep implements the probabilistic formulation. At each round, GenStep learns a conditional search step distribution from historical improvement relations. It then samples starting points from an adaptive region and applies the generated search steps to construct candidate solutions. A local GP guides candidate selection through EI. The newly evaluated solutions update the archive and the starting region, providing feedback for subsequent search step learning and starting-point sampling.

\subsection{Learning to Generate Search Steps from Improvement Relations}
\label{sec:optimization-proposals}

To model \(p(\Delta\mathbf{x}\mid\mathbf{x}^{-})\) in Eq.~\eqref{eq:joint-guided-distribution}, GenStep exploits pairwise improvement relations in the evaluation archive. Although historical observations may not form explicit search trajectories, displacements between solutions of different qualities provide useful supervision for search step construction.

\paragraph{Constructing improvement pairs.}
Let $\mathcal{D}_{n_r}=\{(\mathbf{x}_i,y_i)\}_{i=1}^{n_r}$ denote the archive at round $r$. Treating each archived solution \(\mathbf{x}_i\) as a starting point, we define its set of admissible endpoint indices as:

\begin{equation}
\mathcal{B}_i
=
\{j:y_j<y_i\}\cup\{i\}.
\label{eq:improvement-pairs}
\end{equation}

Each \(j\in\mathcal{B}_i\) defines a training pair \((\mathbf{x}_i,\Delta\mathbf{x}_{ij})\), where \(\Delta\mathbf{x}_{ij}=\mathbf{x}_j-\mathbf{x}_i\). The inclusion of the starting point itself introduces a zero step, allowing the model to learn not only how to move toward better solutions but also when to remain at the current point. This is particularly important when no better endpoint is available in the archive, as it discourages search steps unsupported by observed improvement relations.

To favor steps toward higher-quality solutions, we assign each endpoint a positive weight \(w_j\) based on its objective value and define the empirical conditional distribution as:

\begin{equation}
\widehat{p}(\Delta\mathbf{x}\mid\mathbf{x}_i)
=
\frac{
\sum_{j\in\mathcal{B}_i}
w_j\,\delta_{\Delta\mathbf{x}_{ij}}(\Delta\mathbf{x})
}{
\sum_{j\in\mathcal{B}_i}w_j
},
\label{eq:empirical-update-distribution}
\end{equation}

where $\delta$ denotes a Dirac point mass. The endpoint weights $w_j$ are computed as described in {Appendix}. With distinct objective values, \(n_r\) observations yield \(n_r(n_r-1)/2\) improving pairs, providing rich supervision for search step learning without additional function evaluations or recorded optimization trajectories.

\begin{algorithm}[!t]
\caption{GenStep}
\label{alg:odgm-overview}
\begin{algorithmic}[1]
\raggedright
\hyphenpenalty=10000\relax
\REQUIRE Objective $f$, initial archive $\mathcal{D}_{n_1}$,
rounds $R$, pool size $C$, batch size $B\leq C$
\STATE Initialize generator $\mathcal{G}_\theta$,
$\mathcal{S}_1=[0,1]^d$, and $\mathcal{Q}_0=\emptyset$.

\FOR{$r=1,\ldots,R$}

    \STATE \textbf{Search step learning.}
    Construct improvement sets $\mathcal{B}_i$ by
    Eq.~\eqref{eq:improvement-pairs}.
    \STATE Sample improvement pairs and update $\theta$
    by minimizing Eq.~\eqref{eq:odgm-flow-loss}.

    \STATE \textbf{Starting point sampling.}
    Draw $C$ starting points $\mathbf{x}_c^-\sim q_r$
    over $\mathcal{S}_r$ using Latin hypercube sampling.

    \STATE \textbf{Candidate generation.}
    \FOR{$c=1,\ldots,C$}
        \STATE Sample $\boldsymbol{\epsilon}_c\sim
        \mathcal{N}(\mathbf{0},I_d)$.
        \STATE $\mathbf{d}_c\leftarrow
        \mathcal{G}_\theta(\boldsymbol{\epsilon}_c;\mathbf{x}_c^-)$.
        \STATE Sample $\alpha_c\sim
        \mathcal{U}(1-h_\alpha,1+h_\alpha)$.
        \STATE $\mathbf{x}_c\leftarrow
        \operatorname{reflect}(\mathbf{x}_c^-+\alpha_c\mathbf{d}_c)$.
    \ENDFOR
    \STATE Construct $\mathcal{P}=\{\mathbf{x}_c\}_{c=1}^{C}$.

    \STATE \textbf{Candidate selection.}
    Fit a local GP using $\mathcal{S}_r$ and $\mathcal{Q}_{r-1}$.
    \STATE $\mathcal{E}\leftarrow
    \operatorname{TopB}_{\mathbf{x}\in\mathcal{P}}
    \operatorname{EI}(\mathbf{x})$.
    \STATE Evaluate $\mathcal{E}$ to obtain $\mathcal{Q}_r$.

    \STATE \textbf{Feedback update.}
    Update $\mathcal{S}_{r+1}$ by
    Eq.~\eqref{eq:starting-region-update} using $\mathcal{Q}_r$
    and the previous incumbent.
    \STATE $\mathcal{D}_{n_{r+1}}\leftarrow
    \mathcal{D}_{n_r}\cup\mathcal{Q}_r$.

\ENDFOR
\STATE \textbf{Return} the best solution in $\mathcal{D}_{n_{R+1}}$.
\end{algorithmic}
\end{algorithm}

\paragraph{Training the generative model.}
GenStep employs a conditional flow generator $\mathcal{G}_\theta$ to learn the search step distributions constructed from the archive via flow matching~\citep{lipman2023fm}. For each improvement pair $(i,j)$, 
let $\mathbf{q}_i$ and $\mathbf{u}_{ij}$ denote the starting point and displacement in model coordinates. Given $\boldsymbol{\epsilon}\sim\mathcal{N}(\mathbf{0},I_d)$ and $t\sim\mathcal{U}(0,1)$, we construct a straight interpolation path~\citep{liu2023rectified}:
\[
\mathbf{z}_t=(1-t)\boldsymbol{\epsilon}+t\mathbf{u}_{ij},
\]
whose target velocity is $\mathbf{u}_{ij}-\boldsymbol{\epsilon}$. Training pairs are sampled by drawing $i$ uniformly from the archive and $j$ uniformly from $\mathcal{B}_i$. The conditional velocity field 
$\mathbf{v}_\theta$ is trained by minimizing the weighted flow matching loss:
\begin{equation}
\mathcal{L}(\theta)
= \frac{1}{d}\,\mathbb{E}
\left[
w_j
\left\|
\mathbf{v}_\theta(\mathbf{z}_t,t,\mathbf{q}_i,m)
-(\mathbf{u}_{ij}-\boldsymbol{\epsilon})
\right\|_2^2
\right],
\label{eq:odgm-flow-loss}
\end{equation}
where $m\sim\operatorname{Bernoulli}(1-p_{\mathrm{drop}})$ controls whether the starting point condition is retained, and $p_{\mathrm{drop}}$ is the condition dropout probability~\citep{ho2022cfg}. The model is continually updated as new observations are added to the archive.

\paragraph{Generating candidates.}
Given $C$ starting points $\{\mathbf{x}_c^{-}\}_{c=1}^C$ sampled from the current starting region $\mathcal{S}_r$ (\cref{sec:GenStep-start-region}), GenStep generates search steps as:
\begin{equation}
\mathbf{d}_c=
\mathcal{G}_\theta(\boldsymbol{\epsilon}_c;\mathbf{x}_c^{-}),
\quad
\boldsymbol{\epsilon}_c\sim\mathcal{N}(\mathbf{0},I_d),
\label{eq:conditional-generation}
\end{equation}
where $\mathcal{G}_\theta$ integrates the learned velocity field using classifier-free guidance~\citep{ho2022cfg,zheng2023guidedflows} and returns the corresponding displacement vector in search coordinates. To further enhance search diversity while preserving the generated search directions, we randomly scale the lengths of the generated steps:

\begin{equation}
\mathbf{x}_c=
\operatorname{reflect}(\mathbf{x}_c^{-}+\Delta\mathbf{x}_c),
\quad
\Delta\mathbf{x}_c=\alpha_c\mathbf{d}_c,
\label{eq:generated-candidate}
\end{equation}

where $\alpha_c\sim\mathcal{U}(1-h_\alpha,1+h_\alpha)$ is sampled independently for each candidate, and \(0\leq h_\alpha<1\) controls the range of step length variation. After boundary handling, the resulting candidate pool 
$\mathcal{P}=\{\mathbf{x}_c\}_{c=1}^{C}$ is passed to the acquisition mechanism for selection.

\begin{figure*}[t]
\centering
\includegraphics[width=\textwidth]{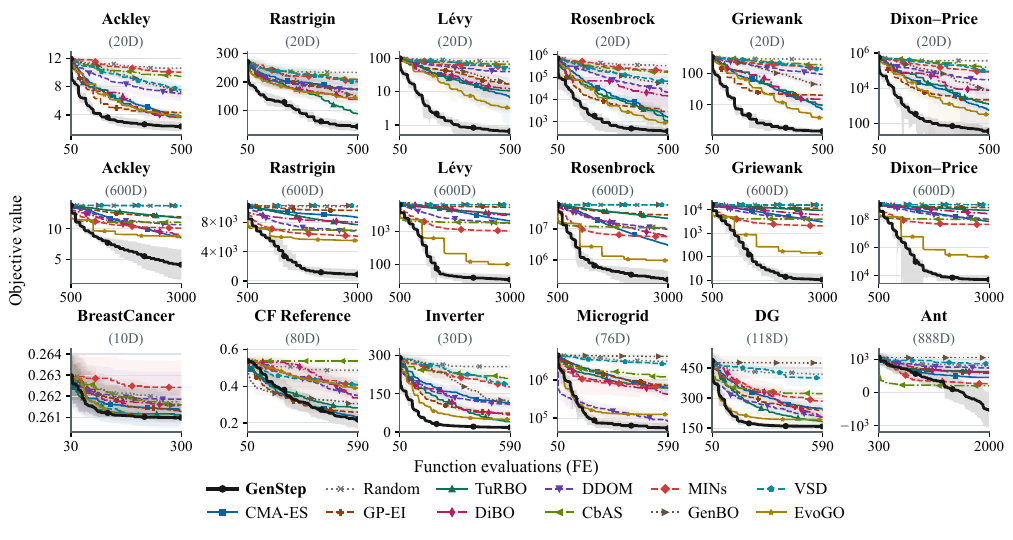}
\caption{Convergence curves on 18 task settings. From top to bottom: 20D synthetic benchmarks (500 FEs), 600D synthetic benchmarks (3,000 FEs), and real-world tasks. Curves show mean best-so-far objective values, with shaded regions indicating one sample standard deviation above and below the mean across paired runs.}
\label{fig:odgm-convergence}
\end{figure*}

\subsection{Feedback-Driven Adaptation of the Starting Region}
\label{sec:GenStep-start-region}

The effectiveness of a search step depends on its starting point. GenStep therefore adapts the starting point distribution \(q(\mathbf{x}^{-})\) in Eq.~(6) using evaluation feedback, concentrating starting points in promising regions while allowing candidates to explore beyond these regions.

\paragraph{Sampling starting points.}
The starting region $\mathcal{S}_r$ is defined as an axis-aligned box with center $\mathbf{c}_r$ and coordinate-wise widths $\mathbf{W}_r$, initially covering the entire search domain. At each round, $C$ starting points are drawn using Latin hypercube sampling (LHS)~\citep{mckay1979lhs}, corresponding to the uniform starting point distribution $q(\mathbf{x}^{-})$ over $\mathcal{S}_r$ in Eq.~\eqref{eq:joint-guided-distribution}.

\paragraph{Updating the region from feedback.}

Inspired by the use of elite solution statistics in CMA-ES~\citep{hansen2001cma}, GenStep adapts the center and widths of \(S_r\) according to the locations and spread of high-quality solutions. To capture recent search progress while retaining historical best information, we combine the latest evaluation batch with the previous incumbent, removing duplicates. The weighted mean $\bar{\mathbf{x}}_r$ and coordinatewise variance $\mathbf{v}_r$ of the top-ranked fraction $\rho$ of this feedback pool are used to compute the preliminary center $\hat{\mathbf{c}}_{r+1}$ and widths $\hat{\mathbf{W}}_{r+1}$:
\begin{equation}
\begin{aligned}
\hat{\mathbf{c}}_{r+1} &= (1-\eta_c)\mathbf{c}_r+\eta_c\bar{\mathbf{x}}_r,\\
\hat{\mathbf{W}}_{r+1} &= \sqrt{(1-\eta_w)\mathbf{W}_r^2+12\eta_w\mathbf{v}_r},
\end{aligned}
\label{eq:starting-region-update}
\end{equation}
where $\eta_c,\eta_w\in[0,1]$ control the adaptation rates of the center and widths, respectively. Since a uniform distribution over an interval of width \(W\) has variance \(W^2/12\), Eq.~(12) smoothly adjusts the mean and coordinatewise variances of the starting point distribution toward those of the elite solutions. This update shifts the region toward promising solutions and adjusts its widths according to their coordinatewise variability. The preliminary center and widths are then adjusted to obtain $\mathbf{c}_{r+1}$ and $\mathbf{W}_{r+1}$, ensuring that the resulting region $\mathcal{S}_{r+1}$ remains within the search domain and contains the best solution evaluated so far.

\subsection{Acquisition-Guided Candidate Selection}
\label{sec:acquisition-refinement}
To determine which generated candidates to evaluate, GenStep uses an acquisition function to implement the selection mechanism in Eq.~(6). This design decouples search step learning from surrogate-guided candidate selection, allowing the generator to learn directly from observed improvement relations.

\paragraph{Scoring the candidate pool.}
To reduce the computational cost of surrogate modeling while retaining information relevant to the current search, a local GP~\citep{eriksson2019turbo} is fitted to archived observations within the smallest axis-aligned box enclosing the current starting region $\mathcal{S}_r$ and the solutions in the previous evaluation batch $\mathcal{Q}_{r-1}$. Each candidate in $\mathcal{P}$ is then scored by EI~\citep{jones1998ego}, using the best objective value in the full archive as the reference, as in Eq.~\eqref{eq:ei}.

\paragraph{Selecting the evaluation batch.}
Given an evaluation batch size \(B\leq C\), GenStep selects the \(B\) candidates with the highest individual EI values:
\begin{equation}
\mathcal{E}
=
\operatorname{TopB}_{\mathbf{x}\in\mathcal{P}}
\operatorname{EI}(\mathbf{x}),
\label{eq:acquisition-selection}
\end{equation}
which implements the selection mechanism associated with event $A$ in Eq.~\eqref{eq:joint-guided-distribution}. Evaluating the selected candidates yields new observations $\mathcal{Q}_r=\{(\mathbf{x},f(\mathbf{x})):
\mathbf{x}\in\mathcal{E}\}$ and updates the archive:
\begin{equation}
\mathcal{D}_{n_{r+1}}
=
\mathcal{D}_{n_r}
\cup
\mathcal{Q}_r.
\label{eq:archive-update}
\end{equation}

The new observations enrich the set of improvement pairs, guide the adaptation of the starting region, and inform local GP fitting in the next round, completing the feedback loop of GenStep. Algorithm~\ref{alg:odgm-overview} summarizes the overall procedure.

\section{Experiments}
\label{sec:experiments}
We evaluate GenStep against 11 baselines on 18 black-box optimization tasks under limited evaluation budgets, including six synthetic functions in 20 and 600 dimensions and six real-world tasks with 10 to 888 decision variables.

\begin{figure*}[!t]
  \centering
  \includegraphics[width=\textwidth]{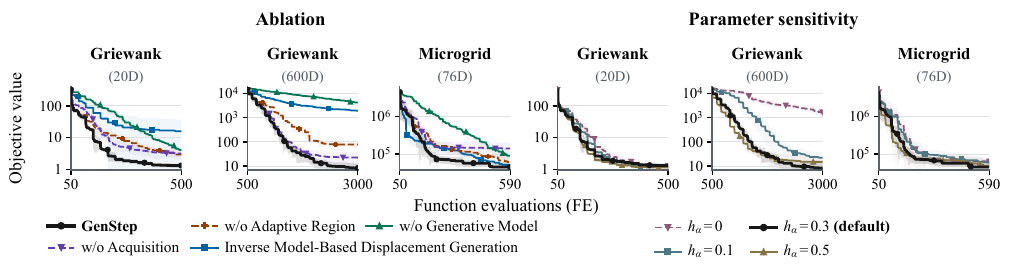}
  \caption{Ablation studies (left) and sensitivity to the search step scaling half-width $h_\alpha$ (right) on Griewank 20D, Griewank 600D, and Microgrid76. Curves show mean best-so-far objective values across five paired seeds. Shading indicates $\pm$1 sample standard deviation.}
  \label{fig:genstep-analysis}
\end{figure*}

\subsection{Baselines and Experimental Setup}
\label{subsec:baselines}
We consider three groups of baselines: two conventional search methods, CMA-ES~\citep{hansen2001cma} and Random Search~\citep{bergstra2012random}; two Bayesian optimization methods, GP-EI~\citep{jones1998ego} and TuRBO~\citep{eriksson2019turbo}; and seven generative optimization methods, DiBO~\citep{yun2025dibo}, DDOM~\citep{krishnamoorthy2023ddom}, CbAS~\citep{brookes2019cbas}, MINs~\citep{kumar2020mins}, GenBO~\citep{oliveira2026genbo}, VSD~\citep{steinberg2025vsd}, and EvoGO~\citep{jiang2026evogo}. Methods originally designed for offline optimization are adapted to incorporate newly acquired evaluations.

All methods share the same initial evaluated solutions for each task and random seed, with initial evaluations counted toward the total budget. The reported results use ten paired seeds for each task. The tables {in Appendix} provide the full comparison results, including those omitted from the main text. We report the mean and sample standard deviation of the best objective values obtained across independent runs. Detailed implementation and experimental settings are provided in Appendix.

\subsection{Synthetic Benchmarks}
\label{subsec:synthetic}

We consider 6 synthetic functions: Ackley, Rastrigin, L\'evy, Rosenbrock, Dixon--Price~\citep{balandat2020botorch}, and Griewank~\citep{papenmeier2025highdim}. The evaluation budgets are 500 and 3,000 function evaluations (FEs) for the 20-dimensional (20D) and 600-dimensional (600D) settings, respectively.

As shown in Figure~\ref{fig:odgm-convergence}, GenStep achieves the lowest mean final objective value on all 6 functions in both dimensional settings. Notably, its advantage becomes more pronounced as the dimensionality increases. Relative to the best baseline on each function, GenStep reduces the mean final objective value by 35.5\%--88.7\% in 20D and 50.9\%--97.7\% in 600D. The relative improvement increases on five of the six functions in 600D, most notably on Rastrigin and Griewank.

These results suggest that learning how to improve existing solutions can be particularly beneficial in high-dimensional optimization. When observations are sparse, directly estimating the distribution of promising solutions can be difficult. GenStep exploits the improvement relations among historical observations to construct numerous training examples without additional function evaluations. By learning conditional distributions of search steps from these examples, GenStep can exploit regularities in how solutions improve while exploring diverse search directions and step lengths.

\subsection{Real-World Tasks}
\label{subsec:real-world}

We further evaluate GenStep on six real-world tasks: BreastCancer10~\citep{sehic2022lassobench}, CF Reference80~\citep{bennet2020photonics}, Inverter30, Microgrid76, DG118~\citep{kumar2020cec,yu2026bocode}, and Ant888~\citep{wang2020lamcts}. These tasks cover diverse applications in machine learning, photonic design, power systems, and policy search, with evaluation budgets ranging from 300 to 2,000 FEs.

As shown in Figure~\ref{fig:odgm-convergence}, GenStep achieves the lowest mean final objective value on all six real-world tasks. Its advantages are particularly pronounced on Inverter30 and Microgrid76, where it reduces the mean final objective value by 56.2\% and 33.9\%, respectively, relative to the best baseline. On Ant888, GenStep achieves a mean final objective value of \(-0.536\times 10^3\), compared with \(0.205\times 10^3\) for the best baseline, further demonstrating its effectiveness in high-dimensional real-world optimization. Additional results are provided in Appendix.

\begin{figure}[!t]
  \centering
  \includegraphics[width=\linewidth]{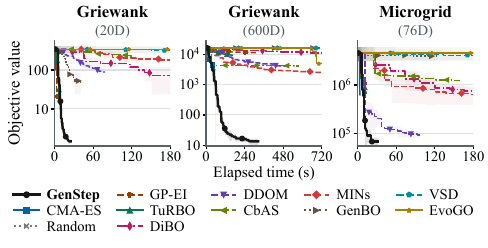}
  \caption{Best-so-far objective value versus wall-clock time on Griewank 20D, Griewank 600D, and Microgrid76. Each curve shows the mean trajectory across three runs with matched seeds, and the shaded region indicates $\pm$1 sample standard deviation.}
  \label{fig:genstep-runtime}
\end{figure}

\section{Additional Analysis}
\label{sec:analysis}

\subsection{Ablation Studies}
\label{subsec:GenStep-ablations}

We evaluate four variants on Griewank 20D, Griewank 600D, and Microgrid76 using five paired seeds. \textbf{Inverse Model-Based Displacement Generation} replaces the search step generator with a score-conditioned inverse model and constructs search steps from sampled starting points to the generated solutions. \textbf{w/o Adaptive Region} samples starting points from the full search domain while retaining the adaptive region for local GP fitting. \textbf{w/o Acquisition} selects candidates uniformly from the generated pool. \textbf{w/o Generative Model} uses LHS to generate candidates within the adaptive region while retaining EI selection.

As shown in Figure~\ref{fig:genstep-analysis} (left), GenStep consistently achieves better convergence than its ablated variants. 
First, Inverse Model-Based Displacement Generation performs worse, particularly on Griewank 600D, where the mean final objective value increases from 8.27 to 1,949.75. Although both methods construct search steps, GenStep explicitly learns how solutions can be improved from historical improvement relations, rather than constructing search steps from independently sampled starting points and endpoints.
Second, removing adaptive region sampling has a greater impact in 600D than in 20D, highlighting the importance of selecting promising starting points in high-dimensional spaces. Third, removing the generative model substantially degrades convergence, showing the advantage of learning improvement-informed search step distributions over LHS sampling. Finally, removing acquisition-guided selection worsens performance on Microgrid76, demonstrating the importance of candidate selection in complex real-world optimization.

\subsection{Parameter Sensitivity}
\label{subsec:GenStep-sensitivity}

The search step multiplier is sampled uniformly from $[1-h_\alpha,1+h_\alpha]$. As shown in Figure~\ref{fig:genstep-analysis} (right), GenStep is relatively insensitive to $h_\alpha$ on Griewank 20D, where different settings yield similar convergence behavior. In contrast, performance becomes considerably more sensitive to this parameter on Griewank 600D. This suggests that step length plays a more critical role in search coverage and optimization progress in higher-dimensional spaces. Random scaling allows GenStep to explore different step lengths, providing greater flexibility in navigating such spaces. On Microgrid76, the default setting $h_\alpha=0.3$ also achieves the lowest mean final objective value, demonstrating the effectiveness of moderate step scaling beyond synthetic benchmarks.

\subsection{Runtime Comparison}
\label{subsec:GenStep-runtime}

To assess the computational efficiency of GenStep, we compare the optimization progress of different methods as a function of wall-clock time under identical evaluation budgets. As shown in Figure~\ref{fig:genstep-runtime}, GenStep achieves substantially better optimization performance than the compared generative baselines over the evaluated time horizons. This favorable balance between optimization performance and computational cost can be attributed in part to its design. By modeling search steps rather than absolute endpoints, GenStep makes optimization updates explicit in the learning target. Conditioning the search step distribution on starting points further allows the model to generate diverse search directions and step lengths from each location. Moreover, applying EI externally to select promising candidates, rather than incorporating acquisition guidance into generative model training, avoids additional acquisition-guided training overhead. Together, these design choices enable effective candidate generation while keeping the generative training procedure computationally lightweight.

\section{Conclusion}
\label{sec:conclusion}

We propose GenStep, a framework that formulates search step construction in black-box optimization as a conditional generative modeling problem. By learning from historical improvement relations, GenStep captures the one-to-many relationship between a starting point and its potential improving search steps, enabling the generation of diverse search directions and step lengths. GenStep further integrates adaptive starting-point sampling and acquisition-guided candidate selection to determine where to initiate search steps and which candidates to evaluate. GenStep achieves the lowest mean final objective value on all 18 tasks and reduces mean wall-clock time by 36.4\%--67.4\% relative to the fastest generative baselines on three representative tasks. These findings highlight the potential of directly modeling search steps for generative black-box optimization, particularly in high-dimensional spaces.

\paragraph{Limitations and Future Work.}

Despite its effectiveness, the stochastic sampling of starting points and search steps can lead to variability in the optimization process across runs. While this stochasticity enables diverse search behavior, it may also affect the consistency of optimization progress. Future work will investigate how to adapt search step generation to local search conditions and evaluation feedback to improve robustness while preserving search diversity.

\clearpage

\bibliography{references}
\bibliographystyle{icml2027}

\end{document}